\documentclass[11pt]{article}

\usepackage[final]{acl}

\usepackage{times}
\usepackage{latexsym}

\usepackage[T1]{fontenc}

\usepackage[utf8]{inputenc}

\usepackage{microtype}

\usepackage{inconsolata}

\usepackage{graphicx}
\usepackage{amsmath}
\usepackage{amssymb}
\usepackage{booktabs}

\title{Beyond Codebook Uniformity: Triplet-Level Metrics and Triplet-Driven Semantic IDs for Generative Retrieval}

\author{\bfseries Xiang Tan$^{1}$ \quad Dongliang Liao$^{1}$ \quad Junwu Du$^{2}$ \quad Haijun Wu$^{2}$ \\
  \bfseries Run He$^{3}$ \quad Shuquan Man$^{1}$ \quad Ziqian Zeng$^{1}$ \quad Huiping Zhuang$^{1,*}$ \\[0.8em]
  $^{1}$South China University of Technology \\
  $^{2}$Tencent \\
  $^{3}$The University of Hong Kong \\
  \texttt{hpzhuang@scut.edu.cn}}

\begin{document}
\maketitle
\renewcommand{\thefootnote}{\fnsymbol{footnote}}
\setcounter{footnote}{1}
\footnotetext{Corresponding author.}


\begin{abstract}
Generative retrieval replaces item IDs with \emph{Semantic IDs} (SIDs) decoded autoregressively by a sequence model.
Playing the role of tokenizer, the codebook largely determines the quality of generative retrieval.
Existing codebook metrics, 
 however, only characterize the global uniformity of code usage and do not reveal whether an individual SID 
 correctly represents its item or separates it from others. To address this problem, we propose two metrics and a matching training objective. Firstly we build a query-centered triplet dataset $(q, a, p, n)$ from large-scale user behavior. On top of this dataset we define \textbf{Overlap}, a prefix-based distance between two SIDs, and \textbf{Pairwise Overlap Ranking (POR)}, the fraction of triplets where a codebook places the positive closer to the anchor than the hard negative. Both metrics correlate strongly with downstream Hit Rate in GR. 
   We then introduce the \textbf{Differentiable Soft Overlap Loss (DSOL)} to incorporate these two metrics into training and optimize the codebook directly. 
   On a public e-commerce benchmark (ESCI-us) and a large-scale industrial video search dataset, 
   DSOL improves HR and POR over standard SID baselines.
\end{abstract}

\section{Introduction}

\begin{figure}[t]
\centering
\includegraphics[width=0.95\linewidth]{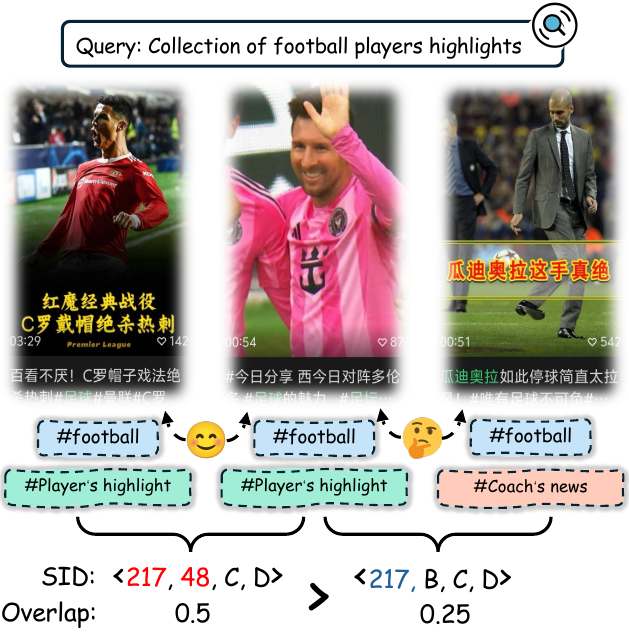}
\caption{An example of SIDs in video search: clips of two football players (Ronaldo, Messi) share a long SID prefix, while a related but semantically off video about a coach (Guardiola) diverges earlier on its SID.}
\label{fig:problem_def}
\end{figure}

Generative retrieval (GR)~\citep{wang2022nci,bevilacqua2022gr,geng2022recommendation} frames retrieval as a sequence-to-sequence problem in which a decoder
 autoregressively emits the identifier of the target item, and it is becoming a practical alternative to the
  ANN-based two-tower paradigm~\citep{tay2022dsi,bevilacqua2022autoregressive}. 
Nowadays, mainstream GR methods replace arbitrary integer IDs with \emph{Semantic IDs} 
  (SIDs), tuples of discrete codes produced by a residual-quantization variational autoencoder 
  (RQ-VAE)~\citep{bevilacqua2022autoregressive,zeghidour2021soundstream}, after which a generative decoder uses beam search to
   produce candidate document IDs for a given query~$q$. Because the codebook acts as a tokenizer that 
   grounds every step of this decoder, it largely determines the quality of GR~\citep{rajput2023tiger}. A growing body of follow-up 
   work targets the codebook directly:
  some efforts redesign the quantizer itself~\citep{letter2024,seater2024,wan2026r3vae}, while others reshape the prefix structure with contrastive signals~\citep{pang2025higr,liu2025catid2,hu2026quasid}.
  Since there are many methods dedicated to improving codebooks, there should also be assessments for codebooks.
   This raises a consequent question: \emph{how do we measure codebook quality?}

A widely accepted intuition is that a good codebook should produce SIDs that fully represent the semantics of an item and remain discriminative against other items~\citep{liu2025catid2}. Figure~\ref{fig:problem_def} illustrates this intuition with a concrete example. In video search, among the videos relevant to a query about football players' highlights, match clips of Cristiano Ronaldo and Messi should share a long SID prefix, while a topically related but semantically off video about Guardiola, who is a coach rather than a player, should diverge from them on SID. A useful codebook-quality metric should be able to measure exactly this kind of discrimination.

However, today's codebook metrics which are frequently used, such as Independent Coding Rate (ICR)~\citep{chen2025onesearch,kuai2024breakinghourglass} and Gini coefficient~\citep{forge2025}, lack the ability to capture semantic relevance at all. They only measure how evenly the codewords are used and say nothing about whether an individual SID correctly represents the semantics of its item. As a result, the offline numbers reported for a codebook are largely disconnected from the downstream retrieval quality we actually care about.

Building on this observation, we construct a query-centered triplet dataset in which $(a, p)$ are drawn from clicked, high-relevance items under the same query. The hard negative $n$ is drawn from items that appeared under the query but were ignored by users and have low query-item relevance, which supplies hard negatives at no extra cost. On top of this triplet structure we introduce \textbf{Overlap}, a prefix-based distance between two SIDs, and \textbf{Pairwise Overlap Ranking (POR)}, the fraction of triplets $(a, p, n)$ on which a codebook correctly places $p$ closer to $a$ than $n$. POR is per-triplet by design and probes the property that matters most for generative retrieval, namely how representative a SID is relative to other candidate items. In the section of experiments, we prove that both POR and the average $\mathrm{Overlap}(a, p)$ track HR@100 strongly, while ICR and Gini show only weak or no correlation with HR. The ranking of codebook methods on POR is also highly correlated with their ranking on HR, so POR can serve as a relative reference signal for retrieval quality and partially obviates expensive end-to-end evaluation.

Finally, we turn Overlap and POR into a training signal. Overlap and POR both rely on hard prefix matching and are not differentiable as written. Building on prior work on differentiable indices~\citep{wang2026dgi,diger2026}, we introduce the \textbf{Differentiable Soft Overlap Loss (DSOL)}, which relaxes Overlap into a differentiable form and uses a margin loss to align training with POR. On a public e-commerce retrieval benchmark (ESCI-us) and a large-scale industrial video search dataset, DSOL improves both HR and POR over standard codebook-learning baselines. Overall, we make the following contributions:
\begin{itemize}
\setlength{\itemsep}{1pt}
\setlength{\parsep}{0pt}
\item We identify that current codebook metrics are global uniformity statistics and do not reflect downstream retrieval quality.
\item We propose \textbf{Overlap} and \textbf{POR}, two triplet-based metrics that probe per-SID representativeness, and show that they correlate strongly with HR@100 across a large tokenizer sweep.
\item We propose \textbf{DSOL}, a differentiable relaxation of Overlap with a margin loss aligned to POR, which improves both HR and POR over standard SID baselines on ESCI-us and a large-scale industrial video search dataset.
\end{itemize}

\section{Related Work}
\label{sec:related}

\subsection{Generative Recommendation with Semantic Identifiers}

The seminal work in generative recommendation, \textbf{TIGER}~\citep{rajput2023tiger}, 
replaces arbitrary IDs with \emph{Semantic IDs} (SIDs) that encode item semantics hierarchically. 
A seq2seq model is then trained to autoregressively generate the next item's SID via 
beam search over the code vocabulary. Subsequent work improves the codebook along 
different axes. A kind of work refines the
\emph{quantizer architecture and regularization}~\citep{seater2024,liu2025catid2,wan2026r3vae,chen2025onesearch}, 
by injecting collaborative signals, tree structure, category priors, or reference-vector guidance into the RQ-VAE objective to improve codebook utilization and semantic cohesion. 
Another kind of work brings \emph{contrastive learning into codebook training}~\citep{hu2026quasid,pang2025higr,letter2024}, using either Hamming distance~\citep{2012Hamming} or InfoNCE~\citep{rusak2025infonce} to align semantic IDs. 
Both adopt a \emph{pairwise} formulation that pulls a positive together and pushes other items apart.
There are also some methods that attempt to further separate the SID to avoid collisions, 
using methods such as OPQ~\citep{ge2013opq,zhao2026rqopq} and FSQ~\citep{mentzer2024finite,xia2026rqfsq} to open up the codebook space.

These works concentrate on the codebook itself reflect a common premise: \textbf{the quality of the SID codebook largely determines the quality of generative retrieval}. When the codebook fails to reflect semantic structure, or when too many items collide on the same identifier, downstream retrieval degrades accordingly.

\subsection{Metrics for Codebook Quality}

Measuring codebook quality is an active line of research. 
A widely used metric~\citep{chen2025onesearch} is the \textbf{Independent Coding Rate (ICR)}, 
the fraction of items that receive a globally unique SID. \citet{forge2025} 
propose the \textbf{Gini coefficient} of per-codeword assignment frequencies as a finer-grained 
indicator of usage imbalance, arguing that a codebook can be evenly utilized yet highly skewed. 
\citet{hu2026quasid} report \emph{SID entropy}. There are also some similar metrics, such as collision rate~\citep{li2025semantic} and codebook utilization rate. All of these metrics, however, characterize only 
\emph{global} properties of the codebook assignment, i.e. how evenly the codebook is used,
 or how cleanly clusters separate in the embedding space. 
 None of them directly ask whether an individual SID \emph{represents} 
 its item and \emph{distinguishes} it from other semantically similar items, 
 which is the property that ultimately matters for beam-search retrieval.

\section{Method}
\label{sec:method}

\begin{figure*}[t]
\centering
\includegraphics[width=\linewidth]{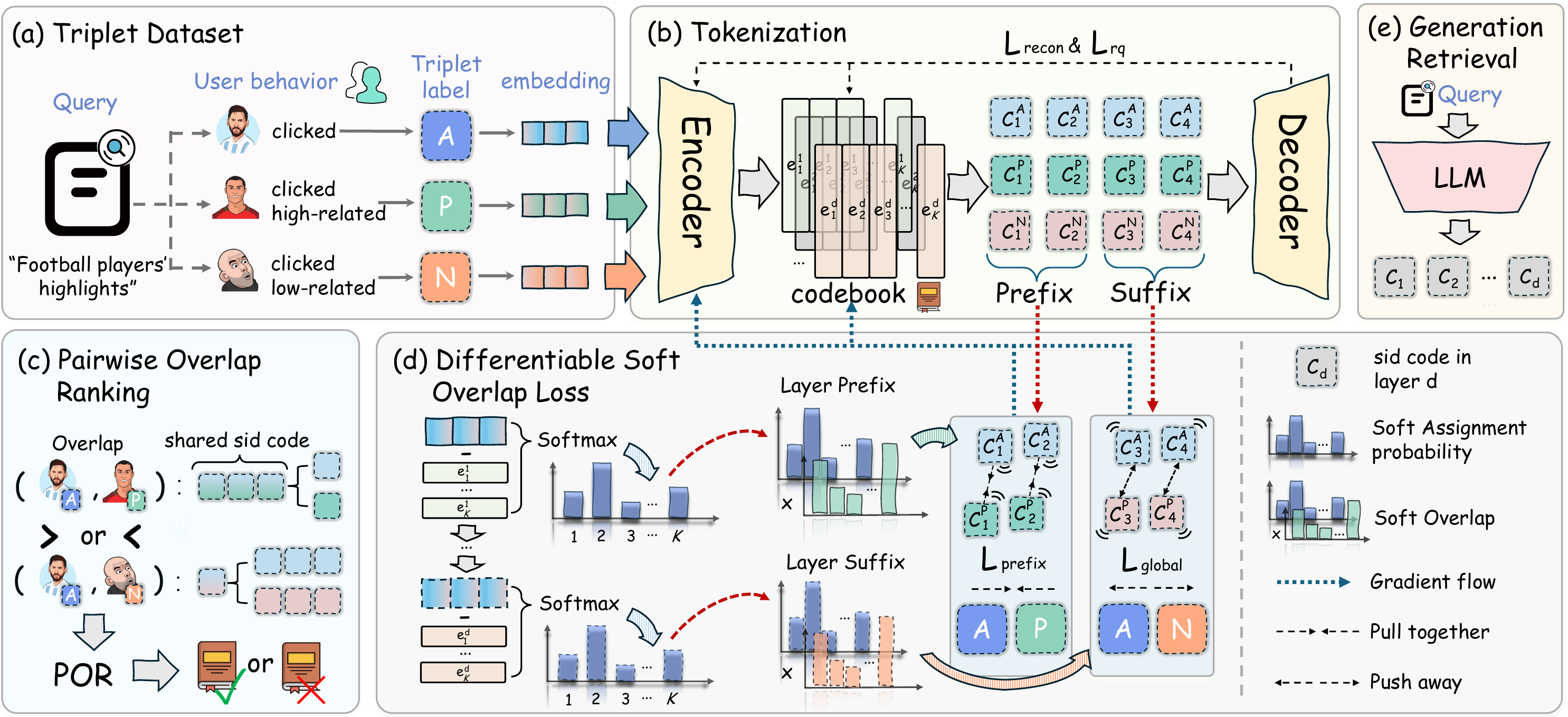}
\caption{Overview of our pipeline. From a query-centered triplet dataset, we define \textbf{Overlap} as the prefix length between two SIDs and aggregate it into \textbf{POR}, a pairwise ranking indicator over $(a,p,n)$ triplets. The \textbf{Differentiable Soft Overlap Loss (DSOL)} relaxes Overlap into a differentiable objective and trains the SID tokenizer toward higher POR, which directly transfers to downstream Hit Rate.}
\label{fig:teaser}
\end{figure*}

As discussed in Section~\ref{sec:related}, existing codebook metrics characterize only global
 properties of the codebook and offer little guidance toward the downstream retrieval metric. 
 We fill this gap in two steps: we first define a principled way to evaluate codebook quality, and then convert that evaluation signal into a training objective. An overview of the full pipeline is shown in Figure~\ref{fig:teaser}.

 First of all, we construct a query-centered triplet dataset that 
 supplies ground-truth notions of ``similar'' and ``dissimilar'' items for any query. 
 On top of these triplets we define two lightweight metrics --- \textbf{Overlap}, a prefix-based distance 
 between two SIDs, and \textbf{POR}, which aggregates Overlap values into a pairwise ranking indicator. 
 Finally, taking direct optimization of Overlap and POR as our design principle, 
 we derive the \textbf{Differentiable Soft Overlap Loss (DSOL)}, 
 a fully differentiable objective whose optimization improves both metrics above and Hit Rate.

\subsection{Triplet Dataset Construction}
\label{sec:triplet}

To evaluate whether a SID correctly represents the semantics of its item, 
we need pairs of items whose relative similarity is known.
We obtain such supervision from the large-scale query log of an \emph{industrial video search} platform. 
For each query $q$ we sample an \emph{anchor} item $a$ that is clicked by users under $q$ with high query--item relevance. 
We then sample a \emph{positive} item $p$ that is also clicked under the same $q$ and is also highly relevant. By construction, $p$ is semantically close to $a$. 
We sample a \emph{negative} item $n$ that appears under $q$ but is not clicked and has low query--item relevance. 
Because $n$ shares the same query context as $a$ and $p$, it is topically related in a broad sense, 
yet it differs from $a$ in the fine-grained semantics that led the user to ignore it. This yields a triplet dataset
\[
\mathcal{D} = \{(q_i,\, a_i,\, p_i,\, n_i)\}_{i=1}^{N},
\]
in which the pair $(a, p)$ should be closer than $(a, n)$ in any reasonable semantic space.

For the public ESCI-us benchmark, where user clicks are unavailable, we take the role of ``clicks'' from the \texttt{Exact} relevance label and the role of ``low-relevance negatives'' from \texttt{Irrelevant} or \texttt{Complement} items under the same query; this preserves the same structure --- positives genuinely answer the query, hard negatives are topically relevant substitutes that do not.

\subsection{Overlap: Measuring SID Similarity}
\label{sec:overlap}

A shared-prefix notion of this form has appeared in prior SID analyses~\citep{singh2024better}, but only as an informal signal rather than for evaluating codebook quality. Inspired by previous work, we propose \textbf{Overlap} as a new metric.
Given a SID of length $L$, written as $\mathbf{c}(x) = (c_0(x), c_1(x), \ldots, c_{L-1}(x))$, we measure the similarity between two SIDs by the length of their shared prefix. Since a SID is generated in a coarse-to-fine manner, agreement on early tokens indicates agreement on broad semantic category, while agreement on later tokens indicates agreement on finer distinctions. Two items that share no prefix should be considered far apart in the SID space, regardless of how many later tokens happen to match.

Formally, we define the \emph{prefix length} of a pair of items $A$ and $B$ as the largest $\ell$ such that the first $\ell$ tokens agree:
\begin{equation}
\begin{split}
  \ell(A, B) = {} &\max \big\{\, \ell \in \{0, 1, \ldots, L\} \,\big|\, \\
  &c_d(A) = c_d(B),\; \forall\, 0 \le d < \ell \,\big\}.
\end{split}
\label{eq:prefix_len}
\end{equation}
The \textbf{Overlap} between two SIDs is the prefix length normalized by the SID length:
\begin{equation}
  \mathrm{Overlap}(A, B) = \frac{\ell(A, B)}{L},
  \label{eq:overlap_hard}
\end{equation}
which takes values in $\{0,\, 1/L,\, 2/L,\, \ldots,\, 1\}$.

This design matches the hierarchical nature of residual quantization: a broken prefix implies that two items were routed into different regions at the coarsest stage of quantization, after which any later-stage coincidence is semantically meaningless. It also matches beam search: once a beam commits to the wrong first token, no amount of matching at later steps can recover the correct item.

\subsection{POR: Pairwise Overlap Ranking}
\label{sec:por}

Given the raw distance between two SIDs, we can now reason about the geometric relations \emph{among} the three members of a triplet. For a single triplet $(a, p, n)$, a good codebook should satisfy $\mathrm{Overlap}(a, p) > \mathrm{Overlap}(a, n)$: this comparative relation is precisely the way we quantify how much genuine semantic information the reconstructed SIDs carry about their items. We now turn this intuition into a formal indicator.

Concretely, for a triplet $(a, p, n) \in \mathcal{D}$ we define the indicator
\begin{equation}
  \mathbb{I}_{>}(a, p, n) =
  \begin{cases}
    1, & \text{if } \mathrm{Overlap}(a, p) \\
       & \quad > \mathrm{Overlap}(a, n), \\
    0, & \text{otherwise.}
  \end{cases}
  \label{eq:por_indicator}
\end{equation}
The \textbf{Pairwise Overlap Ranking (POR)} of a codebook is the expectation of this indicator over the dataset:
\begin{equation}
  \mathrm{POR}(\mathcal{D}) = \frac{1}{|\mathcal{D}|} \sum_{t \in \mathcal{D}} \mathbb{I}_{>}(t) \,\in\, [0, 1],
  \label{eq:por}
\end{equation}
where $t = (a, p, n)$ denotes a triplet in $\mathcal{D}$.
POR answers a precise question: \emph{on what fraction of triplets does the codebook correctly
 place the positive closer to the anchor than the negative?} 
 Unlike ICR or Gini, which measure only global codebook statistics, 
 POR probes whether an individual SID represents its item and separates it from similar but less relevant competitors. 
 Alongside POR, we also track the Overlap averages $\mathbb{E}[\mathrm{Overlap}(a, p)]$, which quantify how tightly positive pairs are pulled together. 
 Subsequently we show empirically that both POR and $\mathbb{E}[\mathrm{Overlap}(a, p)]$ correlate strongly with downstream Hit Rate, confirming that they capture the codebook property most relevant to generative retrieval.

\subsection{Preliminaries: Reconstruction Losses in Generative Retrieval}
\label{sec:rqvae}

Standard generative retrieval tokenizers~\citep{rajput2023tiger} encode an item into a latent $\mathbf{z} = \text{Encoder}(\mathbf{x}) \in \mathbb{R}^D$ and apply an $L$-layer residual quantizer to produce a discrete code tuple $(c_0, \ldots, c_{L-1})$. At layer $d$, given residual $\mathbf{r}^{(d)}$ (with $\mathbf{r}^{(0)} = \mathbf{z}$) and codebook $\{\mathbf{e}_1^{(d)}, \ldots, \mathbf{e}_K^{(d)}\} \subset \mathbb{R}^D$, the quantizer picks the nearest codeword and passes the remainder to the next layer:
\begin{equation}
  \hat{k}^{(d)} = \arg\min_{k} \|\mathbf{r}^{(d)} - \mathbf{e}_k^{(d)}\|^2,
  \label{eq:hard_assign}
\end{equation}
\begin{equation}
  \mathbf{r}^{(d+1)} = \mathbf{r}^{(d)} - \mathbf{e}_{\hat{k}^{(d)}}^{(d)}.
  \label{eq:residual}
\end{equation}
The quantized representation $\hat{\mathbf{z}} = \sum_{d=0}^{L-1} \mathbf{e}_{\hat{k}^{(d)}}^{(d)}$ approximates $\mathbf{z}$, and a decoder $D(\cdot)$ reconstructs the original input from $\hat{\mathbf{z}}$. The tokenizer is trained end-to-end with a reconstruction loss
\begin{equation}
  \mathcal{L}_{\text{recon}} = \|\mathbf{x} - D(\hat{\mathbf{z}})\|_2^2,
  \label{eq:recon}
\end{equation}
together with a residual-quantization loss
\begin{multline}
  \mathcal{L}_{\text{rq}} = \sum_{d=0}^{L-1} \Big( \|\text{sg}[\mathbf{r}^{(d)}] - \mathbf{e}_{\hat{k}^{(d)}}^{(d)}\|_2^2\hphantom{,} \\
  + \eta\, \|\mathbf{r}^{(d)} - \text{sg}[\mathbf{e}_{\hat{k}^{(d)}}^{(d)}]\|_2^2 \Big),
\label{eq:rq}
\end{multline}
where $\text{sg}[\cdot]$ is the stop-gradient operator. The two terms inside $\mathcal{L}_{\text{rq}}$ are the standard codebook loss and commitment loss inherited from the VQ-VAE family, balanced by $\eta$.

\subsection{Differentiable Soft Overlap Loss}
\label{sec:sol}

Having defined POR and Overlap as evaluation indicators, 
we consequently try to make them participate in training and directly optimize these two. 
The obstacle is that both quantities are discrete: the prefix-length 
function in Eq.~\ref{eq:prefix_len} and the pairwise comparison in Eq.~\ref{eq:por_indicator}
 are non-differentiable, so neither can serve as a gradient signal. 
 Inspired by previous works on Gumbel softmax~\citep{jang2017gumbelsoftmax}, we therefore introduce an end-to-end differentiable continuous relaxation of Overlap, 
 on top of which we build a training objective the \textbf{Differentiable Soft Overlap Loss (DSOL)}, 
 casting the Pairwise Overlap Ranking relation itself into a margin-based loss so that the triplet-level ordering drives every gradient step.

\paragraph{Soft Assignment.}
Instead of the hard assignment in Eq.~\ref{eq:hard_assign}, we define a soft assignment probability over codebook entries at layer $d$:
\begin{equation}
  p_k^{(d)}(\mathbf{r}) = \frac{\exp\!\left(-\|\mathbf{r}^{(d)} - \mathbf{e}_k^{(d)}\|^2 / \tau\right)}{\sum_{j=1}^{K} \exp\!\left(-\|\mathbf{r}^{(d)} - \mathbf{e}_j^{(d)}\|^2 / \tau\right)},
  \label{eq:soft_assign}
\end{equation}

where $\tau > 0$ is a temperature parameter.

\paragraph{Layer-wise Soft Overlap.}
For two items $A$ and $B$ with residual vectors $\mathbf{r}_A^{(d)}$ and $\mathbf{r}_B^{(d)}$ at layer $d$, their \emph{soft overlap} is defined as the inner product of their soft assignment distributions:
\begin{equation}
  \text{Overlap}_d(A, B) = \sum_{k=1}^{K} p_k^{(d)}(\mathbf{r}_A) \cdot p_k^{(d)}(\mathbf{r}_B).
  \label{eq:overlap}
\end{equation}
This quantity lies in $(0, 1]$: it approaches $1$ when both items are assigned to the same codebook entry, and approaches $0$ when they are assigned to entirely different entries. Crucially, this construction makes the Overlap computation end-to-end differentiable with respect to the codebook.

\paragraph{Global Margin Ranking Loss.}
We define a weighted global overlap that emphasizes suffix layers:
\begin{equation}
  \widetilde{\text{Overlap}}(A, B) = \frac{\sum_{d=0}^{L-1} w_d \cdot \text{Overlap}_d(A, B)}{\sum_{d=0}^{L-1} w_d},
  \label{eq:weighted_overlap}
\end{equation}
with layer weights $w_0 = w_1 = 0$, $w_2 = w_3 = 1$. The zero weights on prefix layers ensure that this loss does not push negatives away in early layers, allowing negatives to naturally maintain prefix consistency with the anchor. The global margin ranking loss is:
\begin{multline}
  \mathcal{L}_{\text{global}} = \mathbb{E}\big[ \max\big( 0, m + \widetilde{\text{Overlap}}(a, n) \\
  - \widetilde{\text{Overlap}}(a, p) \big) \big],
\label{eq:global_margin}
\end{multline}
where $m$ is the margin hyperparameter.

\paragraph{Prefix Alignment Loss.}
We add a complementary \emph{pull-only} prefix loss whose sole job is to pull
 both $(a,p)$ and $(a,n)$ toward the same coarse buckets at the first two prefix layers.
  Treating each layer overlap as a Bernoulli success probability and reusing the layer weighting
   of Eq.~\ref{eq:weighted_overlap}:%
\nopagebreak[4]
\begin{multline}
  \mathcal{L}_{\text{prefix}} = -{\textstyle\sum_{d}}\, \tilde{w}_d\, \mathbb{E}\big[ \log \text{Overlap}_d(a, p) \\
  + \log \text{Overlap}_d(a, n) \,\big],
\label{eq:prefix_nll}
\end{multline}
with normalized layer weights $\tilde{w}_d = w_d / \sum_{d'} w_{d'}$ and $w_0 = w_1 = 1$, $w_2 = w_3 = 0$. 
The zero weights restrict $\mathcal{L}_{\text{prefix}}$ to prefix layers $0$--$1$. 
The $-\log$ form gives large gradients at small overlaps and saturates as overlap approaches one. With $\mathcal{L}_{\text{prefix}}$ on layers $0$--$1$ and $\mathcal{L}_{\text{global}}$ on layers $2$--$3$, prefix alignment and suffix separation act on disjoint depth ranges.

\paragraph{Combined SOL Objective.}
The full Soft Overlap Loss combines the reconstruction terms with the two complementary triplet terms:
\begin{equation}
  \mathcal{L}_{\text{SOL}} = \mathcal{L}_{\text{recon}} + \mathcal{L}_{\text{rq}} + \alpha \cdot \mathcal{L}_{\text{global}} + \beta \cdot \mathcal{L}_{\text{prefix}},
  \label{eq:sol}
\end{equation}
where $\mathcal{L}_{\text{global}}$ pushes negatives away at the suffix layers and $\mathcal{L}_{\text{prefix}}$ aligns positives at the prefix layers, with $\alpha$ and $\beta$ scaling their contributions on top of the standard reconstruction objective. The downstream generative retrieval model is then trained in the usual way on the frozen SIDs.

\section{Experiments}
\label{sec:experiments}

\begin{table*}[!t]
\centering
\caption{Performance comparison of different retrieval methods on two datasets. HR@$k$ denotes Hit Rate at $k$ and MRR@$k$ denotes Mean Reciprocal Rank at $k$. ICR and POR are codebook-quality metrics and only apply to SID-based methods. Bold indicates the best result and underline indicates the second-best result. Dashes indicate metrics could not be computed in the current run. The results of the table are obtained from multiple runs.}
\label{tab:main_results}
\resizebox{\textwidth}{!}{%
\begin{tabular}{l|cccccc|cccccc}
\toprule
\raisebox{-0.9ex}{\textbf{Model}}
  & \multicolumn{6}{c|}{\textbf{Industrial}}
  & \multicolumn{6}{c}{\textbf{ESCI-us}} \\
  & HR@10 & HR@100 & MRR@10 & MRR@100 & ICR(\%) & POR(\%)
  & HR@10 & HR@100 & MRR@10 & MRR@100 & ICR(\%) & POR(\%) \\
\midrule
BM25       & \underline{$0.153$} & $0.191$ & $0.085$ & $0.097$ & --      & --
           & $0.255$ & $0.405$ & $0.148$ & $0.157$ & --      & -- \\
DPR        & $0.126$ & $0.162$ & $0.069$ & $0.084$ & --      & --
           & \underline{$0.318$} & \underline{$0.482$} & \underline{$0.158$} & \underline{$0.169$} & --      & -- \\
\midrule
RQ-VAE     & $0.113$ & $0.149$ & $0.059$ & $0.081$ & \underline{$71.32$} & $30.58$
           & $0.166$ & $0.237$ & $0.087$ & $0.093$ & $69.68$ & $30.41$ \\
RQ-kmeans  & $0.128$ & $0.157$ & $0.071$ & $0.084$ & $70.81$ & $32.26$
           & $0.231$ & $0.291$ & $0.136$ & $0.140$ & $71.23$ & $31.52$ \\
K-means    & $0.146$ & $0.187$ & $0.083$ & $0.098$ & $\mathbf{72.73}$ & \underline{$34.87$}
           & $0.245$ & $0.306$ & $0.142$ & $0.146$ & \underline{$74.72$} & $32.43$ \\
RQ-OPQ     & $0.145$ & $0.181$ & \underline{$0.086$} & $0.101$ & $68.02$ & $33.92$
           & $0.183$ & $0.267$ & $0.098$ & $0.102$ & $\mathbf{76.36}$ & $19.82$ \\
CRQ-VAE    & $0.151$ & \underline{$0.196$} & $0.079$ & \underline{$0.103$} & $61.32$ & $34.51$
           & $0.314$ & $0.451$ & $0.157$ & $0.162$ & $62.83$ & \underline{$33.02$} \\
\midrule
\textbf{DSOL (Ours)} & $\mathbf{0.166}$ & $\mathbf{0.210}$ & $\mathbf{0.093}$ & $\mathbf{0.108}$ & $66.70$ & $\mathbf{35.31}$
                     & $\mathbf{0.337}$ & $\mathbf{0.495}$ & $\mathbf{0.172}$ & $\mathbf{0.179}$ & $73.39$ & $\mathbf{33.96}$ \\
\bottomrule
\end{tabular}%
}
\end{table*}

We design our experiments around three questions. (\textbf{Q1}) Does DSOL improve downstream generative retrieval relative to standard SID baselines on both public and industrial datasets? (\textbf{Q2}) Is POR a better metric for codebook quality than the global uniformity metrics (ICR, Gini) used today, i.e., does it track HR more reliably? (\textbf{Q3}) Do the individual components of DSOL (the prefix alignment loss and the global margin loss) contribute to its final performance?

\subsection{Experimental Setup}

\paragraph{Datasets.}
We evaluate on two retrieval corpora chosen to cover the public e-commerce and industrial search settings.
\textbf{ESCI-us}~\citep{reddy2022esci} is the US slice of the Amazon ESCI benchmark with approximately 482k items in our processed corpus (Table~\ref{tab:appendix_stats}) and four relevance grades (\textit{Exact}, \textit{Substitute}, \textit{Complement}, \textit{Irrelevant}). For triplet construction we take Exact items as the anchor/positive pool and Irrelevant/Complement items under the same query as hard negatives. \textbf{Industrial} is an industrial-scale search log from a commercial search platform; triplets are built from user clicks and a calibrated relevance score. Both datasets are tokenized with SIDs of length $L = 4$ and codebook size $K = 256$.

\paragraph{Baselines.}
We compare against a ladder of retrievers, organized by paradigm:
(1) \textbf{Sparse} --- BM25~\citep{robertson2009probabilistic} over the item text fields;
(2) \textbf{Dense} --- DPR~\citep{karpukhin2020dpr} with FAISS search~\citep{johnson2019faiss};
(3) \textbf{Quantization tokenizers} --- \textbf{RQ-VAE}~\citep{rajput2023tiger} (the TIGER tokenizer), \textbf{K-means}~\citep{bradley2000kmeans,luo2025qarm} with residual clustering, and \textbf{RQ-OPQ}~\citep{chen2025onesearch};
(4) \textbf{SID improvements} --- \textbf{CRQ-VAE}~\citep{pang2025higr}, a cluster-regularized residual quantizer trained with contrastive supervision.
For all quantization-based methods we fix the downstream generative model and only replace the SID tokenizer, which isolates the contribution of codebook quality.

\paragraph{Generative backbone and training.}
We use a decoder-only Qwen3-0.6B~\citep{qwen2024} as the GR backbone on Industrial and an MT5-base~\citep{xue2021mt5} on ESCI-us. Training uses AdamW with learning rate $10^{-4}$, batch size $32$--$128$ (dataset dependent) and 30 epochs.

\paragraph{Metrics.}
We report Hit Rate at $\{10, 100\}$ (HR@$k$) and Mean Reciprocal Rank at $\{10, 100\}$ (MRR@$k$) on the SID generation task, together with the codebook-quality metrics $\mathrm{Overlap}(a, p)$ and POR. For the correlation study (Section~\ref{sec:metric_correlation}) we additionally report ICR and the Gini coefficient to demonstrate the contrast.

\subsection{Main Results}

Table~\ref{tab:main_results} reports HR@$k$, MRR@$k$, ICR, and POR on Industrial and ESCI-us. 
Three patterns stand out. First, against every generative retrieval baseline as well as BM25 and DPR, DSOL attains the best HR on both datasets: HR@100 of $0.210$ on Industrial and $0.495$ on ESCI-us, which shows that our codebook optimization is effective. DSOL also leads on MRR@10 and MRR@100 on both datasets. Second, DSOL achieves the highest POR among SID tokenizers ($35.31\%$ on Industrial, $33.96\%$ on ESCI-us), confirming that the loss does optimize the pairwise overlap ranking it was designed for. We further quantify the correlation between POR and HR in Section~\ref{sec:metric_correlation}.

The margin between DSOL and CRQ-VAE deserves a closer look, since both methods apply some form of contrastive supervision to the codebook. CRQ-VAE lacks an explicit suffix-separation mechanism: its ICR is markedly lower ($61.32$ on Industrial), suffix codes are reused more often, distinct items collide on the same SID, and retrieval performance drops accordingly. DSOL avoids this by combining prefix alignment with an explicit suffix margin loss, which helps to yield both higher ICR and higher HR.

\subsection{Analysis of Codebook Metrics}
\label{sec:metric_correlation}

\begin{figure}[t]
\centering
\includegraphics[width=0.85\linewidth]{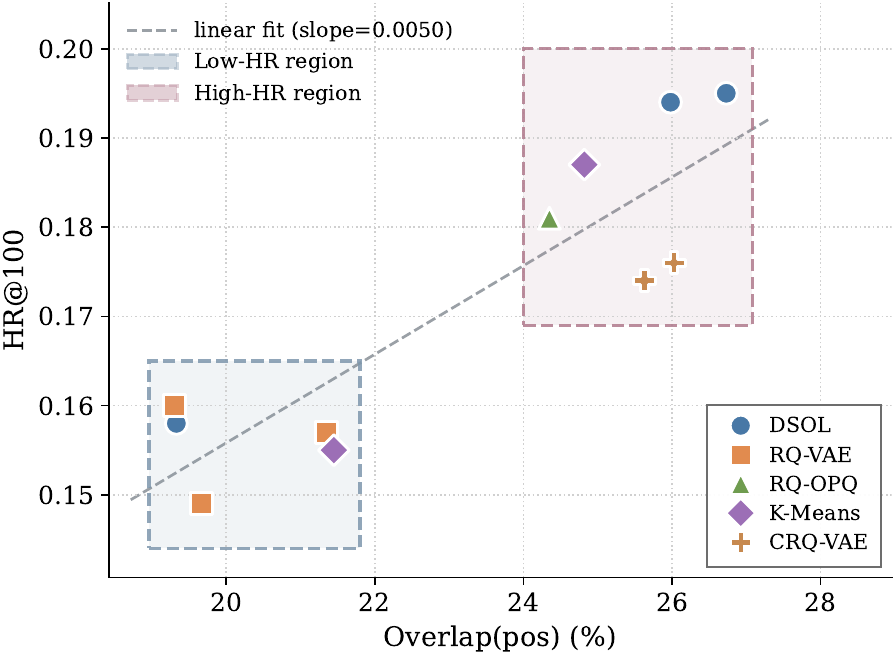}\\
{\scriptsize (a) $\mathrm{Overlap}(a, p)$ vs. HR@100}\\[4pt]
\includegraphics[width=0.85\linewidth]{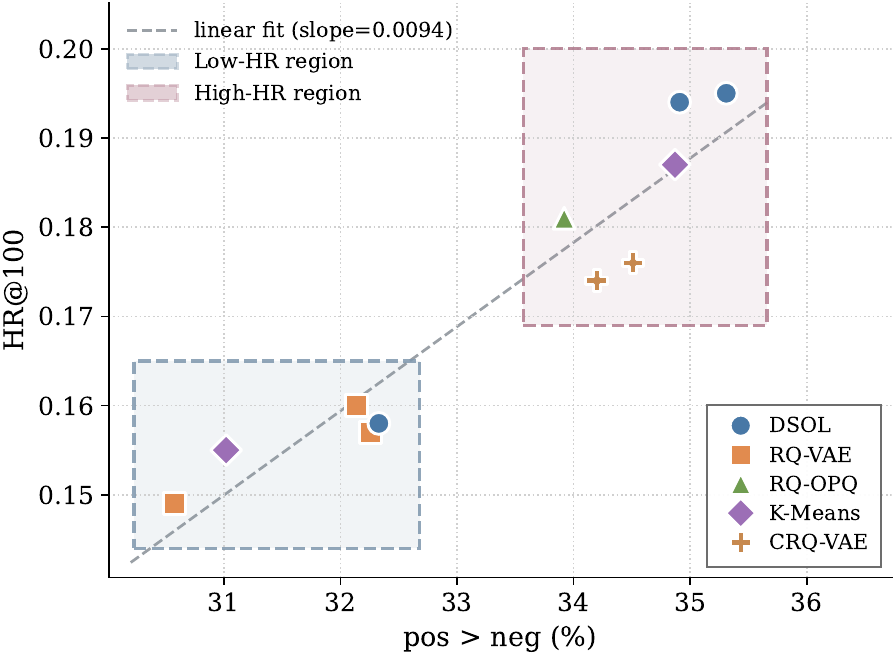}\\
{\scriptsize (b) POR vs. HR@100}
\caption{POR-family metrics track HR@100 with a single near-linear trend: $r = 0.89$ for $\mathrm{Overlap}(a, p)$ and $r = 0.95$ for POR.}
\label{fig:metric_vs_hr}
\end{figure}

To address Q2, we sweep several SID tokenizers
 (RQ-VAE, K-means, CRQ-VAE, RQ-OPQ and DSOL) 
 on the same corpus with identical downstream training and record the codebook metrics together with HR@100. Figure~\ref{fig:metric_vs_hr} shows that the two POR-family metrics track HR@100 along a single monotone, near-linear trend, with Pearson $r = 0.89$ for $\mathrm{Overlap}(a, p)$ and $r = 0.95$ for POR. In contrast, the global uniformity metrics in Table~\ref{tab:metric_correlation} are uninformative ($|r| < 0.35$ for both ICR and Gini): 
 they describe how evenly the codebook is used, but not whether a given SID is representative of its item. 
 We will display the sample points of Gini and ICR in the Appendix to show their trends with HR@100.

\begin{table}[t]
\centering
\small
\caption{Pearson correlation between codebook metrics and downstream HR@100. POR-family metrics are far better aligned with retrieval quality than global uniformity metrics.}
\label{tab:metric_correlation}
\begin{tabular}{lc}
\toprule
\textbf{Metric} & \textbf{Pearson $r$ vs. HR@100} \\
\midrule
ICR & $-0.33$ \\
Gini & $0.24$ \\
\midrule
$\mathrm{Overlap}(a, p)$ & $\mathbf{0.89}$ \\
POR & $\mathbf{0.95}$ \\
\bottomrule
\end{tabular}
\end{table}

\subsection{Ablation Study}
\label{sec:ablation}

Table~\ref{tab:ablation} adds DSOL's two terms one at a time on top of an RQ-VAE baseline. Starting from baseline, adding $\mathcal{L}_{\text{global}}$ slightly lowers both HR and POR ($0.145$, $30.2\%$): on its own, the suffix-only push pulls codewords apart and gives no compensating prefix alignment. Adding $\mathcal{L}_{\text{prefix}}$, in contrast, raises both metrics ($0.193$, $34.1\%$), since constraining the prefix keeps semantically similar items in the same coarse bucket. Full DSOL combines the two and reaches the highest POR and HR@100. The two terms thus play complementary roles, with $\mathcal{L}_{\text{global}}$ providing the suffix-level separation and $\mathcal{L}_{\text{prefix}}$ providing the prefix-level alignment.

\begin{table}[t]
\centering
\small
\caption{Ablation of DSOL components on Industrial. HR@100 is the downstream retrieval metric; POR is the triplet-ordering metric DSOL is designed to optimize.}
\label{tab:ablation}
\begin{tabular}{lcc}
\toprule
\textbf{Variant} & \textbf{HR@100} & \textbf{POR} \\
\midrule
RQ-VAE (baseline) & $0.149$ & $30.6\%$ \\
\quad + $\mathcal{L}_{\text{global}}$ & $0.145$ & $30.2\%$ \\
\quad + $\mathcal{L}_{\text{prefix}}$ & $0.193$ & $34.1\%$ \\
\textbf{DSOL (full)} & \textbf{0.210} & \textbf{35.3\%} \\
\bottomrule
\end{tabular}
\end{table}

\subsection{Qualitative Case Study}

\begin{figure}[t]
\centering
\begin{minipage}{0.48\linewidth}
\centering
\includegraphics[width=\linewidth]{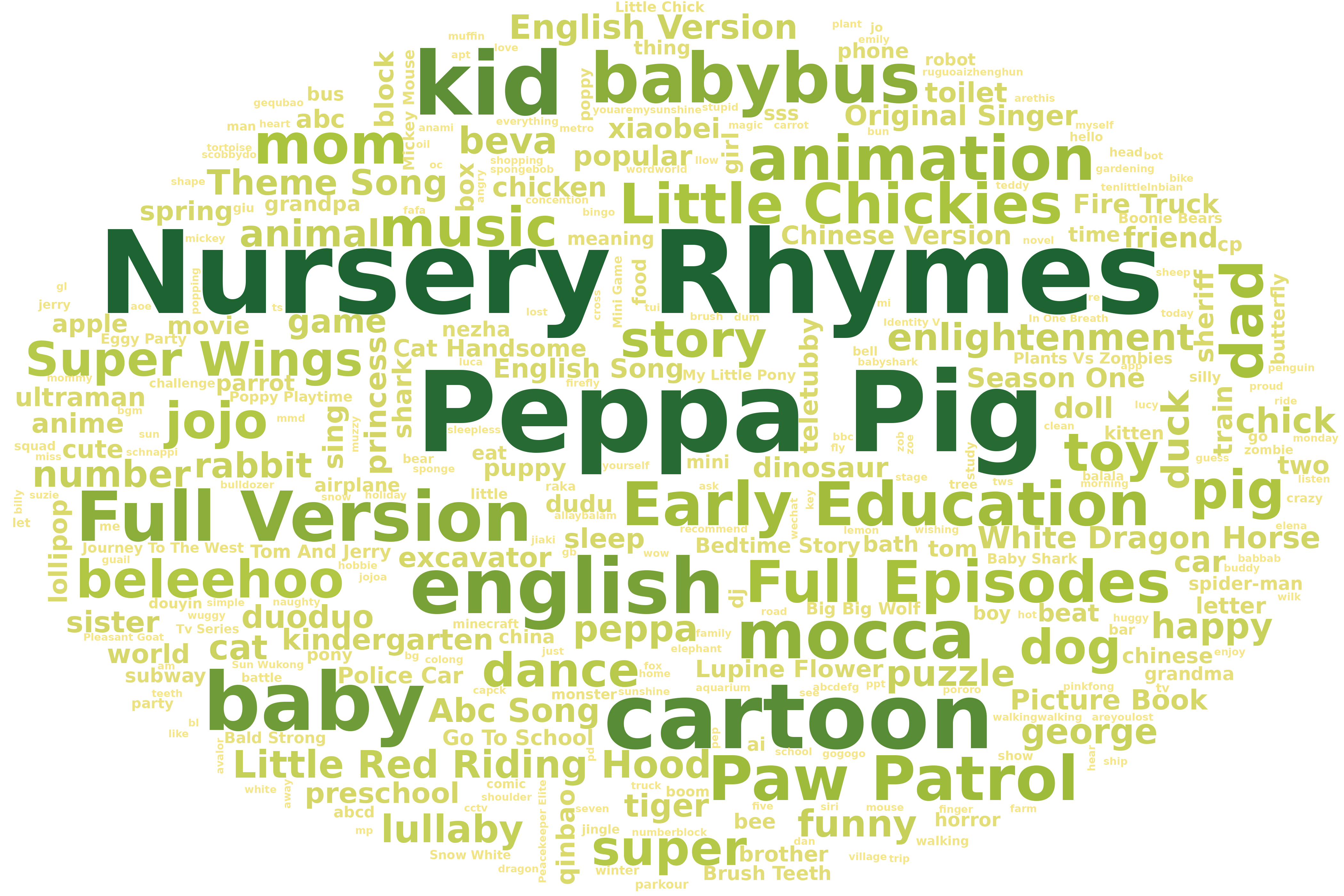}\\[1pt]
{\scriptsize (a) DSOL --- \texttt{A\_77}}
\end{minipage}\hfill
\begin{minipage}{0.48\linewidth}
\centering
\includegraphics[width=\linewidth]{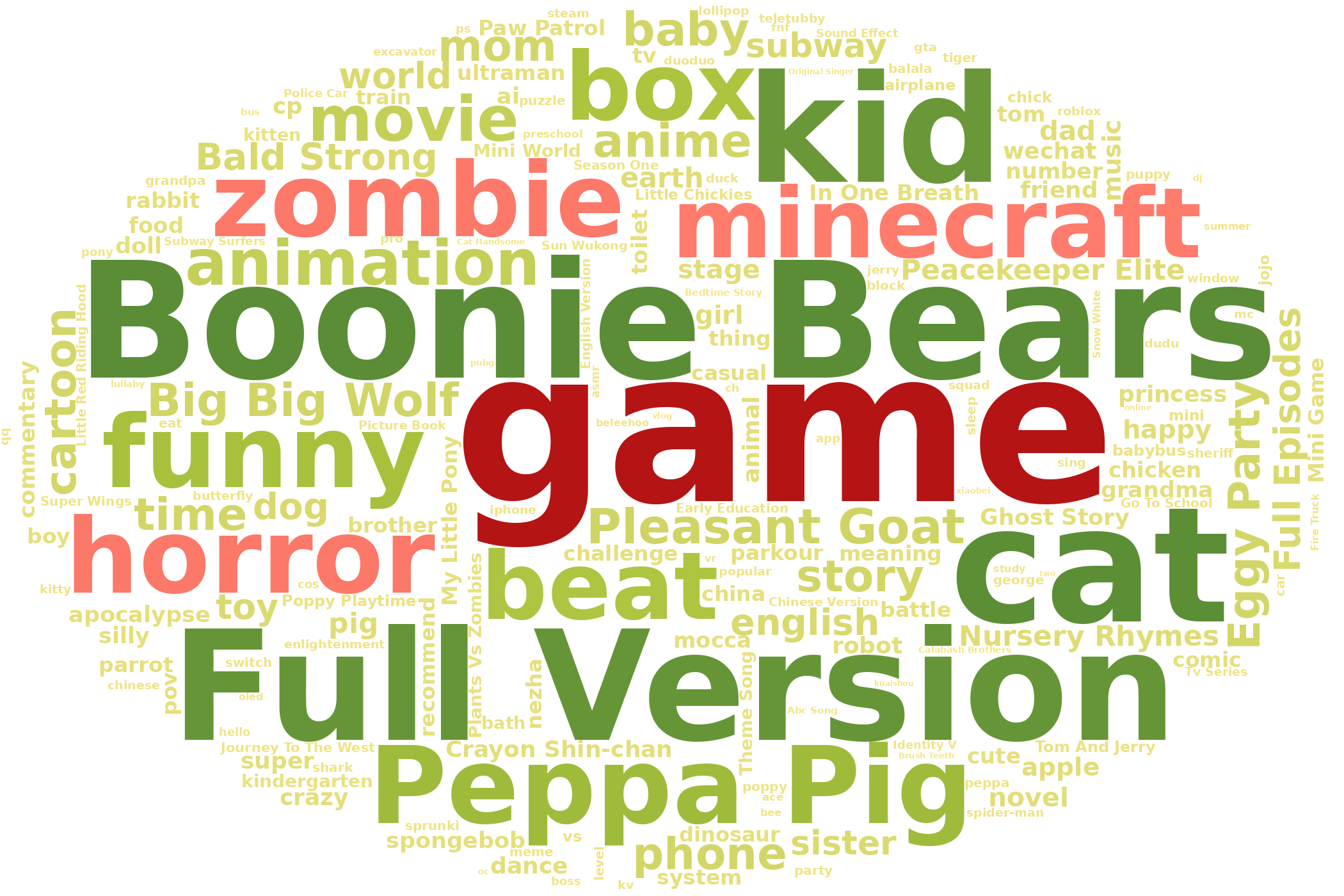}\\[1pt]
{\scriptsize (b) RQ-VAE --- \texttt{A\_2}}
\end{minipage}
\caption{Word clouds of the dominant first-layer pre-image under the same query. Red words in (b) are annotations for tokens semantically off the query intent.}
\label{fig:wordcloud}
\end{figure}

For one high-volume query from the industrial-search log---\emph{``Peppa Pig Complete Collection (Chinese version)''}---we compare the SIDs that DSOL and RQ-VAE assign to seven returned videos (Table~\ref{tab:case_study}). Under DSOL all SIDs share the prefix \textcolor{red}{\texttt{A\_77, B\_71}}.
In contrast, under RQ-VAE the videos scatter across four first-layer codes, and the four sharing \textcolor{blue}{\texttt{A\_2}} use three distinct second-layer codes. The same gap shows up at the corpus level (Figure~\ref{fig:wordcloud}): DSOL's \texttt{A\_77} pre-image consists of children-animation tokens (\emph{Peppa}, \emph{cartoon}, \emph{kids}), whereas RQ-VAE's \texttt{A\_2} pre-image mixes the cartoon head with off-topic words highlighted in red (e.g., game- and horror-related), which we manually marked after the run as semantically inconsistent with the query intent. The numerical gap measured by $\mathrm{Overlap}(a, p)$ and HR@100 thus has a clean linguistic correlate: DSOL's prefix codes carry query intent and RQ-VAE's do not.

\begin{table}[t]
\centering
\footnotesize
\setlength{\tabcolsep}{2pt}
\caption{SIDs assigned by DSOL and RQ-VAE to distinct videos retrieved under the same query \emph{Peppa Pig Complete Collection (Chinese version)} on Industrial. The \textcolor{red}{red} prefix is shared by all seven DSOL SIDs. The \textcolor{blue}{blue} first-layer code is shared by four RQ-VAE SIDs.}
\label{tab:case_study}
\begin{tabular}{c|c}
\toprule
\multicolumn{2}{c}{\textbf{Q: Peppa Pig Complete Collection (Chinese version)}} \\
\midrule
\textbf{DSOL (Ours)} & \textbf{RQ-VAE} \\
\midrule
\texttt{<\textcolor{red}{A\_77,B\_71},C\_137,D\_208>} & \texttt{<\textcolor{blue}{A\_2},B\_68,C\_246,D\_218>} \\
\texttt{<\textcolor{red}{A\_77,B\_71},C\_191,D\_248>} & \texttt{<\textcolor{blue}{A\_2},B\_223,C\_250,D\_117>} \\
\texttt{<\textcolor{red}{A\_77,B\_71},C\_239,D\_115>} & \texttt{<A\_114,B\_196,C\_23,D\_102>} \\
\texttt{<\textcolor{red}{A\_77,B\_71},C\_171,D\_84>}  & \texttt{<A\_247,B\_21,C\_195,D\_218>} \\
\texttt{<\textcolor{red}{A\_77,B\_71},C\_239,D\_166>} & \texttt{<A\_151,B\_89,C\_170,D\_218>} \\
\texttt{<\textcolor{red}{A\_77,B\_71},C\_129,D\_119>} & \texttt{<\textcolor{blue}{A\_2},B\_68,C\_50,D\_218>} \\
\texttt{<\textcolor{red}{A\_77,B\_71},C\_137,D\_8>}   & \texttt{<\textcolor{blue}{A\_2},B\_63,C\_103,D\_218>} \\
\bottomrule
\end{tabular}
\end{table}

\subsection{Hyperparameter Sensitivity}
\label{sec:sensitivity}

\begin{figure}[t]
\centering
\includegraphics[width=0.85\linewidth]{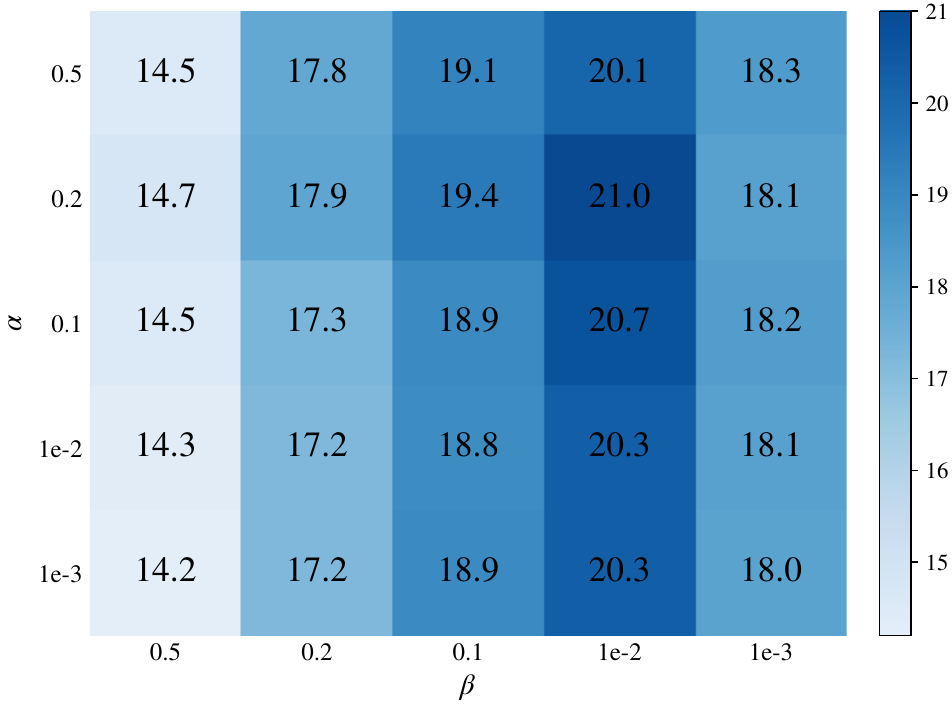}
\caption{Sensitivity analysis of the $\mathcal{L}_{\text{global}}$ weight $\alpha$ and the $\mathcal{L}_{\text{prefix}}$ weight $\beta$. Cell values show HR@100 as a percentage.}
\label{fig:sensitivity}
\end{figure}

We sweep the two SOL coefficients $\alpha$ and $\beta$ over a $5 \times 5$ grid in $\{0.5, 0.2, 0.1, 10^{-2}, 10^{-3}\}$ on Industrial and report HR@100 in Figure~\ref{fig:sensitivity}. Across the broad central region (any $\alpha$ paired with $\beta \in \{10^{-2}, 10^{-1}\}$), HR@100 ranges from $0.188$ to $0.210$, indicating that DSOL is largely insensitive to either coefficient. Performance only drops sharply at $\beta = 0.5$, where HR@100 ranges from $0.142$ to $0.147$ because an overweighted prefix loss collapses the codebook into a single coarse bucket. $\beta = 10^{-3}$ is also slightly worse since the prefix signal becomes too weak. The plateau around $(\alpha, \beta) = (0.2, 10^{-2})$ confirms that DSOL is robust within a sensible range.

\subsection{Cost of POR Evaluation vs.\ Downstream SFT}
\label{sec:cost}

POR is designed as a cheap proxy that tells us whether a codebook is worth pushing through SFT. Table~\ref{tab:cost} compares the cost of computing POR with that of a full SFT round on Qwen3-0.6B (8$\times$H20 96G). Compared with SFT, POR adds only about $1.8$\,GB of disk for the triplet embedding cache and $4.8$\,MB for the docid triplet table. Because POR only compares the longest matching prefix among the three triplet members, the computation is extremely lightweight. On the $629{,}736$-triplet Industrial set it finishes in roughly $10$ seconds with no GPU usage, while SFT takes $118$ minutes to converge. This asymmetry matters when sweeping codebook sizes, layer counts, loss variants, and seeds. Using POR as a pre-filter, where SFT runs only on candidates above a POR threshold, lets compute concentrate on the candidates with the highest expected downstream gain.

\begin{table}[h]
\centering
\footnotesize
\setlength{\tabcolsep}{4pt}
\caption{Resource cost of POR vs.\ SFT (8$\times$H20 96G).}
\label{tab:cost}
\begin{tabular}{lcc}
\toprule
\textbf{Stage} & \textbf{Extra Disk} & \textbf{Wall Time} \\
\midrule
POR & $1.8$\,GB emb. $+$ $4.8$\,MB triplets & $\sim 10$\,s (CPU) \\
SFT & none & $118$\,min \\
\bottomrule
\end{tabular}
\end{table}

\section{Conclusion}

We argued that codebook quality for generative retrieval should be 
measured by a per-triplet ranking indicator rather than a global uniformity
 statistic. 
 On top of a prefix-based Overlap distance we proposed POR,
  which correlates strongly with downstream HR (Pearson $r \approx 0.9$) where ICR and Gini do not. Turning POR into a training objective gave DSOL,
   a differentiable loss with asymmetric prefix-pull and suffix-push constraints. 
   DSOL improves HR and POR over the strongest SID baseline on two datasets,
   showing that the metric and the loss optimize the same property. 
   The metric-as-loss recipe of defining what matters per item and then deriving its continuous relaxation should generalize to other generative-retrieval problems where discrete structure meets ranking objectives.

\section*{Limitations}

Firstly, we do not yet report online A/B test results. The online serving pipeline is still under development and we report only offline metrics in this paper.
Additionally, our triplet construction relies on both an interaction signal (e.g., clicks) and a query--item relevance signal. It therefore generalizes naturally to any industrial setting that exposes the two signals together, but it does not directly cover datasets that provide neither. In such cold-supervision scenarios, building reliable triplets is itself an open problem that we leave to future work. 

\section*{Acknowledgments}
This research was supported by CCF-Tencent Rhino-Bird Open Research Fund, the National Natural Science Foundation of
China (62306117 and 62406114), the Guangdong S\&T Programme (2025B0101120007), the
Guangdong Basic and Applied Basic Research Foundation (2026A1515011478, 2026A1515011710 and 2025A1515011413) 
and GJYC program of Guangzhou (2024D03J0005).


\bibliography{custom}

\clearpage
\appendix

\section{Triplet Construction Details per Dataset}
\label{sec:appendix_triplet}

On Industrial, positives are items with click $> 0$ and a relevance model score above $0.6$ (out of $1$) under the anchor's query; negatives are items with zero clicks and a relevance score below $0.35$ under the same query; the anchor itself is drawn from the clicked high-relevance pool. On ESCI-us, where click logs are absent, the positive pair uses two items with \texttt{Exact} label under the same query, and the negative is drawn from \texttt{Irrelevant} or \texttt{Complement} items under the same query. We require anchor, positive and negative to be distinct items and filter out duplicates. Because the number of triplets that can be constructed on ESCI-us is large, we randomly sub-sample $50{,}000$ triplets to keep training cost comparable across datasets. The resulting corpus sizes are summarized in Table~\ref{tab:appendix_stats}.

\begin{table}[h]
\centering
\footnotesize
\setlength{\tabcolsep}{6pt}
\caption{Statistics of the processed datasets used in this paper. \textbf{Triplet} denotes the number of (anchor, positive, negative) triplets used for SID training; on ESCI we randomly sub-sample $50{,}000$ from a much larger pool.}
\label{tab:appendix_stats}
\begin{tabular}{lrrr}
\toprule
Dataset & Docs & Queries & Triplet \\
\midrule
ESCI-us    & $482{,}105$   & $277{,}348$ & $50{,}000$ \\
Industrial & $5{,}406{,}830$ & $408{,}031$ & $629{,}736$ \\
\bottomrule
\end{tabular}
\end{table}

\section{Hyperparameters}
\label{sec:appendix_hp}

Throughout all experiments we fix the softmax temperature $\tau = 0.5$ and the ranking margin $m = 0.2$. For the two SOL coefficients in Eq.~\eqref{eq:sol}, $\alpha$ scales the global margin ranking loss $\mathcal{L}_{\text{global}}$ (suffix separation) and $\beta$ scales the prefix alignment loss $\mathcal{L}_{\text{prefix}}$ (prefix pulling). We use $\alpha = 0.2$ and $\beta = 10^{-2}$, and the same set of hyperparameters is adopted across the two datasets in Table~\ref{tab:main_results} (Industrial and ESCI-us) and the additional AOL4PS evaluation in Appendix~\ref{sec:appendix_aol}.

\section{Additional Public Search Dataset}
\label{sec:appendix_aol}

To further evaluate the robustness and generalizability of DSOL, we additionally evaluate on \textbf{AOL4PS}, a public search dataset. On this dataset, we conduct POR--HR correlation experiments with the five quantization tokenizer baselines used in the main results together with DSOL, under the setting of code length $L = 4$ and codebook size $K = 256$.

\begin{table}[h]
\centering
\footnotesize
\setlength{\tabcolsep}{6pt}
\caption{Results of different quantization tokenizers on AOL4PS with $L = 4$ and $K = 256$. The best value per metric is in \textbf{bold} and the second-best is \underline{underlined}.}
\label{tab:appendix_aol}
\begin{tabular}{lcccc}
\toprule
\textbf{Method} & HR@10 & HR@100 & ICR(\%) & POR(\%) \\
\midrule
RQ-VAE   & $0.434$ & $0.473$ & $79.4$ & $37.8$ \\
KMeans   & $0.461$ & $\underline{0.527}$ & $\mathbf{88.7}$ & $50.1$ \\
RQ-Kmeans & $0.425$ & $0.481$ & $\underline{85.4}$ & $37.1$ \\
RQ-OPQ   & $0.402$ & $0.516$ & $63.8$ & $45.6$ \\
CRQ-VAE  & $\mathbf{0.479}$ & $0.520$ & $81.5$ & $\underline{50.7}$ \\
\textbf{DSOL} & $\underline{0.472}$ & $\mathbf{0.533}$ & $82.6$ & $\mathbf{52.8}$ \\
\bottomrule
\end{tabular}
\end{table}

The results on AOL4PS further demonstrate the robustness and generalizability of DSOL on a public search dataset. DSOL achieves the best HR@100 among all compared tokenizer methods, reaching $0.533$, and also obtains the highest POR score of $52.8\%$.

Moreover, the results again show a strong association between POR and downstream HR@100: tokenizers with lower POR, such as RQ-VAE and RQ-Kmeans, also obtain relatively lower HR@100, while methods with higher POR, such as KMeans, CRQ-VAE, and DSOL, achieve better HR@100. This further supports our claim that POR is a reliable codebook-quality metric and can serve as an effective proxy for downstream generative retrieval performance.

\section{Effect of Generative Backbone Scale}
\label{sec:appendix_scale}

The Industrial results in Section~\ref{sec:experiments} fix the generative retriever to Qwen3-0.6B so that any HR/MRR change can be attributed to the SID tokenizer alone. To check that DSOL's gain over TIGER is not specific to one backbone, we replace it with Qwen3-0.6B/1.7B/4B and rerun SFT on Industrial; all other settings match the main experiments.

Table~\ref{tab:appendix_scale} indicates that backbone scale has only a limited impact on retrieval quality in this setup, while the tokenizer choice is consistently decisive: at every scale, DSOL outperforms TIGER on both HR@100 and MRR@100.

\begin{table}[h]
\centering
\small
\caption{Effect of generative backbone scale on Industrial.}
\label{tab:appendix_scale}
\begin{tabular}{llcc}
\toprule
\textbf{Backbone} & \textbf{Tokenizer} & \textbf{HR@100} & \textbf{MRR@100} \\
\midrule
Qwen3-0.6B & TIGER          & $0.149$ & $0.081$ \\
           & \textbf{DSOL}  & $\mathbf{0.210}$ & $\mathbf{0.108}$ \\
\midrule
Qwen3-1.7B & TIGER          & $0.155$ & $0.083$ \\
           & \textbf{DSOL}  & $\mathbf{0.214}$ & $\mathbf{0.109}$ \\
\midrule
Qwen3-4B   & TIGER          & $0.163$ & $0.088$ \\
           & \textbf{DSOL}  & $\mathbf{0.221}$ & $\mathbf{0.118}$ \\
\bottomrule
\end{tabular}
\end{table}

\section{Codebook Geometry Ablations}
\label{sec:appendix_codebook_geo}

We further ablate the two axes of the residual quantization codebook: the per-layer codebook size $K$ and the SID length $L$. We report HR@$\{10, 50, 100\}$ together with POR for both TIGER and DSOL on Industrial.

\subsection{Effect of Codebook Size}
\label{sec:appendix_codebook}

We fix $L = 4$ and sweep the per-layer codebook size $K \in \{128, 256, 512, 1024\}$. Results are shown in Table~\ref{tab:appendix_codebook}. Both tokenizers peak at $K = 256$ and then regress as $K$ keeps increasing. When the codebook is too small, the SID space becomes overcrowded and semantically distinct items collide on neighbouring codes; when it is too large, each codeword covers only a thin slice of items, so the per-bucket signal is no longer well concentrated. POR is consistent with HR@100 and also peaks at $K = 256$.

\begin{table}[h]
\centering
\footnotesize
\setlength{\tabcolsep}{4pt}
\caption{Effect of codebook size $K$ on Industrial.}
\label{tab:appendix_codebook}
\begin{tabular}{llcccc}
\toprule
$K$ & \textbf{Tokenizer} & HR@10 & HR@50 & HR@100 & POR (\%) \\
\midrule
128 & TIGER          & $0.093$ & $0.120$ & $0.139$ & $29.2$ \\
    & \textbf{DSOL}  & $\mathbf{0.146}$ & $\mathbf{0.184}$ & $\mathbf{0.197}$ & $\mathbf{33.4}$ \\
\midrule
256 & TIGER          & $0.113$ & $0.142$ & $0.149$ & $30.6$ \\
    & \textbf{DSOL}  & $\mathbf{0.166}$ & $\mathbf{0.198}$ & $\mathbf{0.210}$ & $\mathbf{35.3}$ \\
\midrule
512 & TIGER          & $0.110$ & $0.137$ & $0.140$ & $29.0$ \\
    & \textbf{DSOL}  & $\mathbf{0.163}$ & $\mathbf{0.190}$ & $\mathbf{0.201}$ & $\mathbf{33.4}$ \\
\midrule
1024 & TIGER         & $0.075$ & $0.109$ & $0.123$ & $28.1$ \\
     & \textbf{DSOL} & $\mathbf{0.141}$ & $\mathbf{0.174}$ & $\mathbf{0.182}$ & $\mathbf{32.3}$ \\
\bottomrule
\end{tabular}
\end{table}

\subsection{Effect of Number of Layers}
\label{sec:appendix_layers}

We fix $K = 256$ and sweep the SID length $L \in \{3, 4, 5\}$ on Industrial (Table~\ref{tab:appendix_layers}). When $L = 3$ we set the prefix region to the first layer, and when $L = 5$ we extend it to the first three layers. HR@100 again peaks at $L = 4$ for both tokenizers: a shorter SID under-tokenizes the catalog, while a longer SID stretches the residual cascade into deeper layers where the per-layer signal is dominated by noise. For DSOL, POR decreases monotonically as $L$ grows ($37.7\% \to 35.3\% \to 31.7\%$), which does not exactly track HR; this confirms that POR is a relative, comparison-based indicator rather than a strict replacement of HR. Across all three depths, DSOL outperforms TIGER, indicating that the loss remains stable as $L$ varies.

\begin{table}[h]
\centering
\footnotesize
\setlength{\tabcolsep}{4pt}
\caption{Effect of number of layers $L$ on Industrial.}
\label{tab:appendix_layers}
\begin{tabular}{llcccc}
\toprule
$L$ & \textbf{Tokenizer} & HR@10 & HR@50 & HR@100 & POR (\%) \\
\midrule
3 & TIGER          & $0.105$ & $0.131$ & $0.140$ & $32.8$ \\
  & \textbf{DSOL}  & $\mathbf{0.148}$ & $\mathbf{0.187}$ & $\mathbf{0.199}$ & $\mathbf{37.7}$ \\
\midrule
4 & TIGER          & $0.113$ & $0.142$ & $0.149$ & $30.6$ \\
  & \textbf{DSOL}  & $\mathbf{0.166}$ & $\mathbf{0.198}$ & $\mathbf{0.210}$ & $\mathbf{35.3}$ \\
\midrule
5 & TIGER          & $0.098$ & $0.130$ & $0.138$ & $28.0$ \\
  & \textbf{DSOL}  & $\mathbf{0.161}$ & $\mathbf{0.189}$ & $\mathbf{0.199}$ & $\mathbf{31.7}$ \\
\bottomrule
\end{tabular}
\end{table}

\section{ICR / Gini vs.\ Downstream HR}
\label{sec:appendix_icr_gini}

\begin{figure}[h]
\centering
\includegraphics[width=0.85\linewidth]{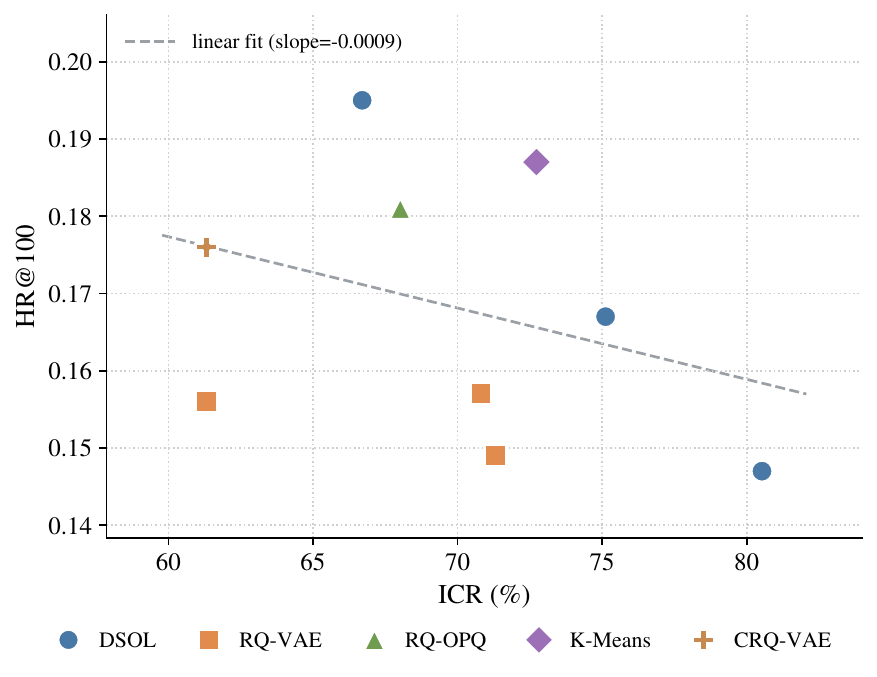}\\
{\scriptsize (a) ICR vs. HR@100}\\[4pt]
\includegraphics[width=0.85\linewidth]{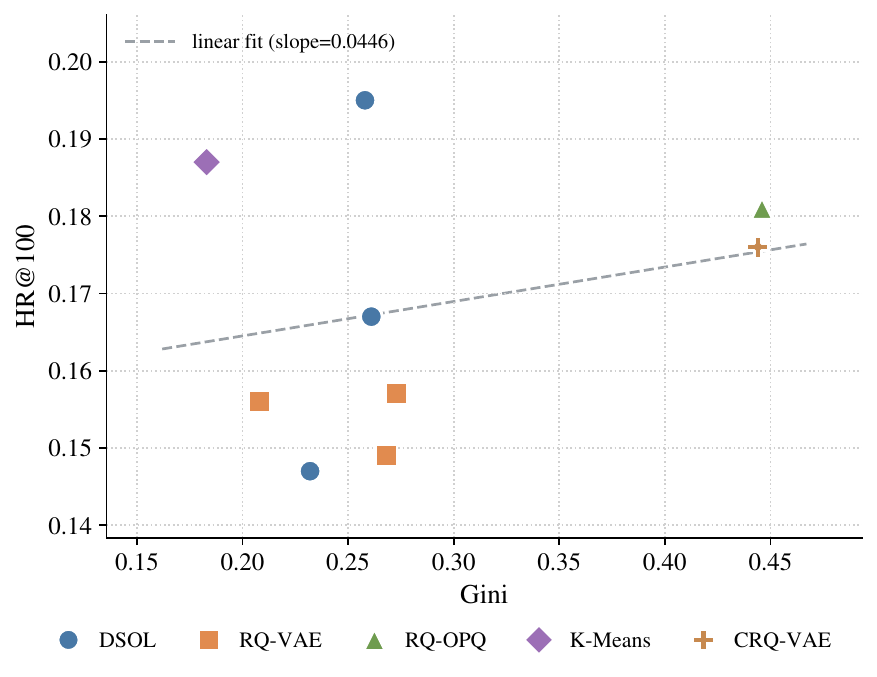}\\
{\scriptsize (b) Gini vs. HR@100}
\caption{Global uniformity metrics show no clear trend with HR@100, in contrast to the POR-family metrics in Figure~\ref{fig:metric_vs_hr}.}
\label{fig:icr_gini_vs_hr}
\end{figure}

Section~\ref{sec:metric_correlation} reports that ICR and Gini are weakly correlated with downstream retrieval quality (Table~\ref{tab:metric_correlation}). Figure~\ref{fig:icr_gini_vs_hr} plots ICR and Gini against HR@100. Each panel shows nine observations across the five tokenizer methods in Figure~\ref{fig:metric_vs_hr}. Neither variable yields a clean trend: the points form a flat cloud, and within-method variants spread along the metric axis without consistently moving HR@100. This contrasts with the near-linear trends in Figure~\ref{fig:metric_vs_hr}, confirming that uniformity-based metrics describe how evenly the codebook is used but say little about whether a particular SID is representative of its item.

\section{Visualization of Triplet Data}
\label{sec:appendix_visualization}

\begin{figure*}[!t]
\centering
\begin{minipage}{0.48\linewidth}
\centering
\includegraphics[width=\linewidth]{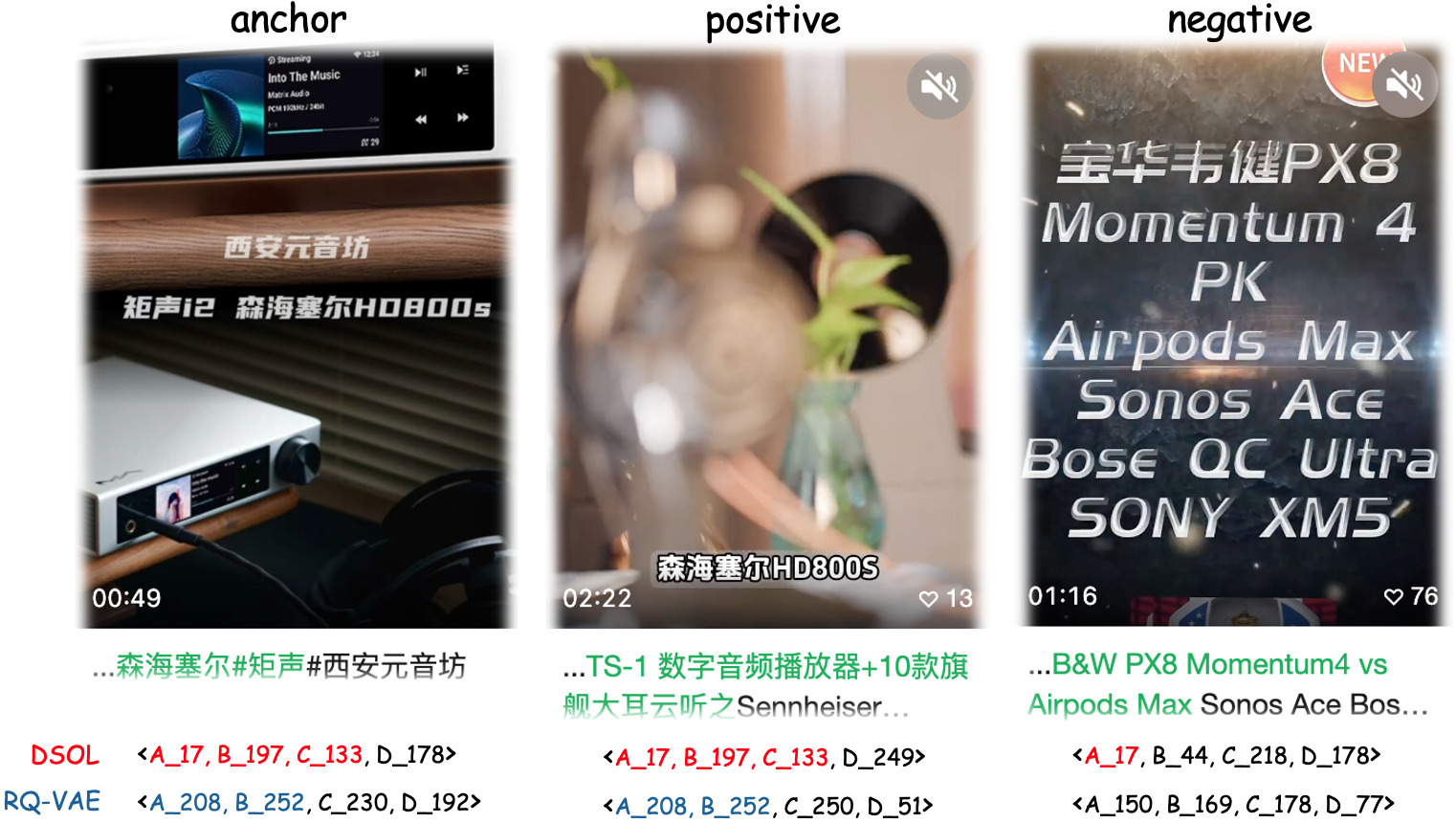}\\[1pt]
{\scriptsize (a) Headphone review}
\end{minipage}\hfill
\begin{minipage}{0.48\linewidth}
\centering
\includegraphics[width=\linewidth]{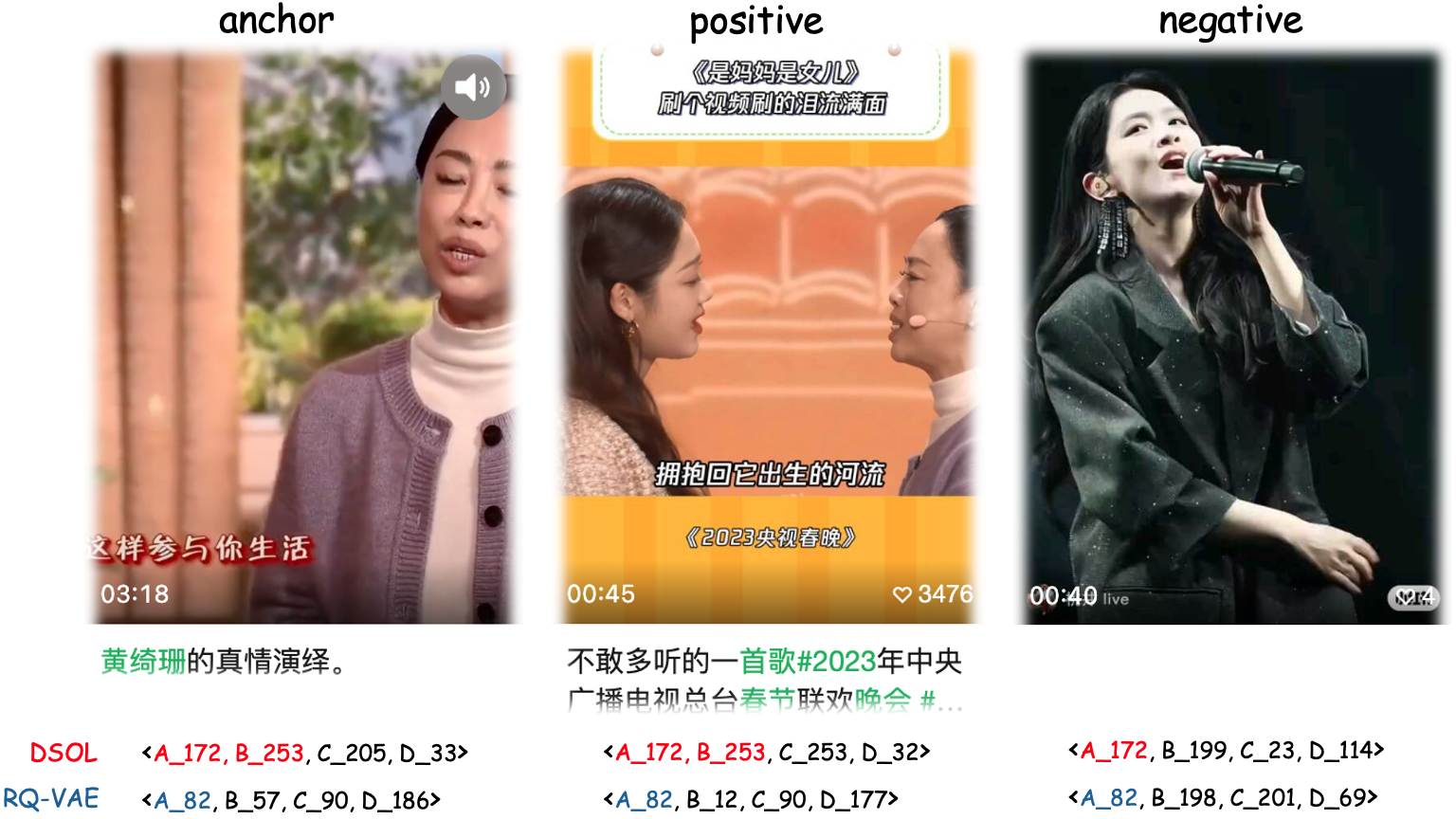}\\[1pt]
{\scriptsize (b) Concert performance}
\end{minipage}\\[6pt]
\begin{minipage}{0.48\linewidth}
\centering
\includegraphics[width=\linewidth]{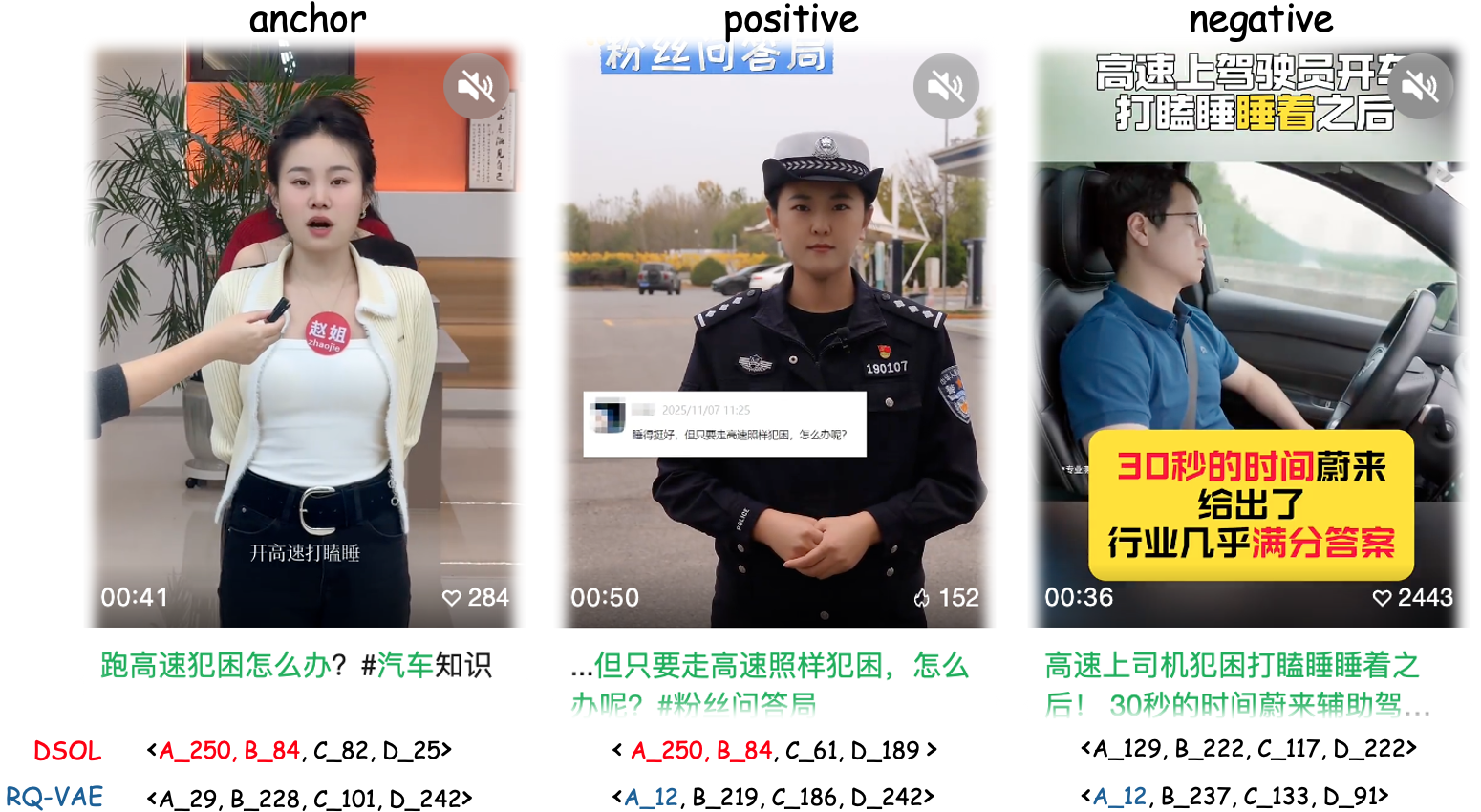}\\[1pt]
{\scriptsize (c) Highway drowsiness}
\end{minipage}\hfill
\begin{minipage}{0.48\linewidth}
\centering
\includegraphics[width=\linewidth]{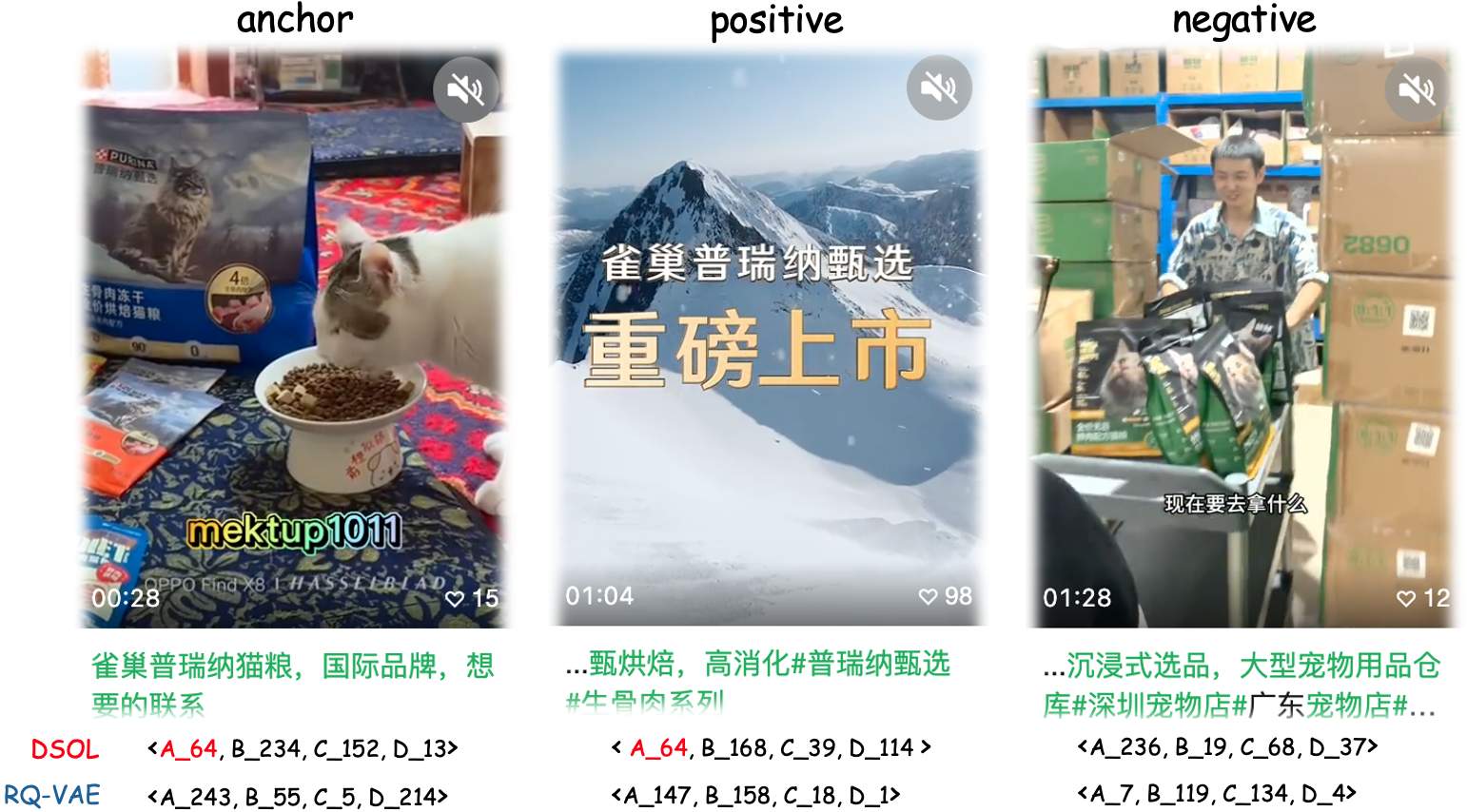}\\[1pt]
{\scriptsize (d) Cat food}
\end{minipage}
\caption{Triplet examples from the Industrial dataset, together with the SIDs assigned by DSOL and by the RQ-VAE baseline. (a) headphone reviews; (b) Spring Festival Gala concert clips; (c) highway drowsiness; (d) cat food.}
\label{fig:triplet_cases}
\end{figure*}

To illustrate the structure of our triplet dataset and how it guides codebook training, we visualize a few cases of different genres in Figure~\ref{fig:triplet_cases}. For each triplet, we also show the SIDs produced by DSOL and by the RQ-VAE baseline so that the codebook-level difference is directly observable.

\subsection{Headphone Review}
\label{sec:appendix_vis_headphone}

In Figure~\ref{fig:triplet_cases}(a), both the anchor $a$ and the positive $p$ are reviews of the Sennheiser HD800S headphone, while the negative $n$ is a side-by-side comparison of several headphone models that does not include the HD800S. All three videos belong to the headphone category, but $a$ and $p$ share a clearly stronger semantic link, so the codebook should give $(a, p)$ a longer shared prefix than $(a, n)$. Under DSOL the prefix structure follows this expectation, whereas RQ-VAE fails to separate $n$ from $(a, p)$ at the early layers.

\subsection{Concert Performance}
\label{sec:appendix_vis_concert}

In Figure~\ref{fig:triplet_cases}(b), the anchor $a$ and positive $p$ are two clips of the same Spring Festival Gala duet performed by Qishan Huang and Curley G, while the negative $n$ is a solo performance by Curley G alone. Although $n$ shares a performer with $(a, p)$, the song and the staging are different. DSOL's SIDs reflect this by giving $(a, p)$ a longer common prefix while letting $n$ diverge earlier, while RQ-VAE assigns more uniform prefixes that fail to capture this distinction.

\subsection{Highway Drowsiness}
\label{sec:appendix_vis_drowsy}

In Figure~\ref{fig:triplet_cases}(c), $a$ and $p$ are short clips about \emph{how to stay awake while driving on the highway}, while $n$ is nominally about ``highway drowsiness'' but is actually a review of advanced driver-assistance systems. DSOL pulls $a$ and $p$ together at the prefix layers, whereas under RQ-VAE $a$ and $p$ already disagree at the first codebook layer, which illustrates the baseline's weakness at grouping items that share fine-grained semantics.

\subsection{Cat Food}
\label{sec:appendix_vis_catfood}

In Figure~\ref{fig:triplet_cases}(d), $a$ and $p$ are both promotional clips for the same brand of cat food, while $n$ is a behind-the-scenes look at a cat-food factory. DSOL again gives $(a, p)$ a long shared prefix. The fact that $n$ shares no codes with $(a, p)$ under either tokenizer most likely reflects a genuinely large semantic gap between consumer-facing promotion and industrial-line content.

\section{Discussion on Robustness to Noisy Triplets}
\label{sec:appendix_noise}

Implicit-feedback triplets can be noisy: position bias, user diversity, and query ambiguity may produce triplets where the assumed ordering $\mathrm{Overlap}(a,p) > \mathrm{Overlap}(a,n)$ does not hold. When a negative is in fact more relevant to the query than the anchor or positive, the triplet becomes unreliable and may inject conflicting gradients into the margin loss of DSOL.

Our industrial pipeline does not rely on raw click signals alone. As described in Appendix~\ref{sec:appendix_triplet}, a positive must have at least one click and a relevance-model score above $0.6$, while a negative must have zero clicks and a relevance score below $0.35$ under the same query. This relevance-score gating acts as a lightweight consistency filter that ensures a clear contrast between positive and negative items before training.

In settings without explicit relevance signals, a simpler and more rudimentary denoising rule may be applied: retain only triplets satisfying $\cos(a, q) > \cos(n, q)$, which directly removes cases where the negative is semantically closer to the query than the anchor. We leave this direction to future work.

\end{document}